\documentclass[runningheads]{llncs}
\usepackage[T1]{fontenc}
\usepackage{newtxtext}       %
\usepackage[varvw]{newtxmath}       

\usepackage{graphicx}
\begin{document}
\title{Hologram detection and dynamic presentation attack for remote identification}
%
%
\author{Joris Voerman\inst{1}\orcidID{0009-0005-0974-4668} \and
Quoc Bao Dang\inst{1}\orcidID{0000-0001-5376-6972} \and
Nicolas Sidere\inst{1}\orcidID{0000-0001-6719-5007} \and
Jean-Christophe Burie\inst{1}\orcidID{0000-0001-7323-2855}}

\authorrunning{J. Voerman et al.}
%
\institute{La Rochelle University, La Rochelle, France
\email{\{joris.voerman,quoc.dang,nicolas.sidere,jean-christophe.burie\}@univ-lr.fr}}
\maketitle              
\begin{abstract}
Hologram analysis remains a significant challenge in remote Identity Document (ID) verification, particularly for detecting forgeries. Despite its importance, there are only few solutions in the State-of-the-Art (SotA) outside of specially designed hardware for hologram capture. Yet, holograms are a crucial security feature: they are highly resistant to falsification and can be observed in standard video captures, unlike other features such as infrared properties. One of the distinctive features of holograms is their dynamic appearance, which means that counterfeiters must attempt to imitate this characteristic using various techniques.

In this article, we propose an extensive evaluation of a State-of-the-Art video transformer against dynamic and static presentation attacks on Identity Documents forged with hologram imitations. This model is used to detect holograms in simple videos captured by smartphones and has so far only been evaluated in static attack scenarios. The model demonstrates its ability to detect the presence of holograms and, where applicable, to verify their authenticity. We tested our model using limited training data case and in cross-dataset classification. The model beats the state of the art in overall Recall and on static and other non-hologram fraud, but is competitive in detecting dynamic attacks using imitated holograms.

\end{abstract}
\section{Introduction}
\label{sec:intro}
This project focuses on developing advanced methods for remote ID verification through smartphone applications, particularly in the banking and insurance sectors. For these actors, verifying the legitimacy of an identity document in remote situations is vital for mitigating identity theft and various types of fraud. The need for these solutions has increased significantly in recent years, a trend that has been amplified by the COVID-19 pandemic and its ongoing effects.

Using a user-recorded clip inevitably presents several challenges for validating ID documents, as the risk of fraud increases when many conventional anti-counterfeiting security features (watermarks, fluorescent fibers, reaction to UV light, etc.) cannot be verified under such circumstances. A hologram, however, can easily be captured with a simple video recording under artificial light, which makes it a crucial element in the battle against document fraud. It is very hard to forge without specialized equipment and difficult to replicate.

The scarcity of training data adds to the difficulty of the task. It is challenging to gather even a small dataset with a handful of samples, since IDs are extremely sensitive and protected data. However, a new dataset, derived from MIDV-Holo, the main dataset in this field, has recently been released: MIDV-DynAttack. It provides only mock documents, not directly modeled on any real country, but covering a variety of presentation attack scenarios, including dynamic attacks that imitate a hologram. Before the release of MIDV-DynAttack, no dataset was available to evaluate this type of dynamic attack, even though such attacks account for a significant proportion of the most effective attacks against existing models.

Computational resources are also a limiting factor in our setting. Solutions used in settings
this kind of context should ideally be fast and cost-effective without sacrificing optimal performance. Our solution is part of an architecture in which a server is queried and must respond as quickly as possible.

The main contribution of this work is an extensive evaluation of a SotA video transformer for hologram detection, covering the MIDV-DynAttack dataset and its various challenges.

\section{Related Works}
\label{sec:SoA}
Several studies have addressed the problem of ID hologram detection and reconstruction, although the field remains relatively underexplored. The most notable contributions are the MIDV-Holo dataset with its baseline, proposed in \cite{midvholo}, and the MIDV-DynAttack dataset, proposed by Pouliquen et al.  \cite{Dynattack} together with its own baseline.

The baseline approach of MIDV-Holo relies on pixel-wise classification using hue and saturation features extracted from video frames. While it achieves reasonably good results and partially reconstructs the hologram, it remains highly sensitive to noise, such as overexposure. The baseline approach of MIDV-DynAttack, HoloVerif, concentrates video analysis on a small area around the photo's Region Of Interest (ROI), potentially missing modifications occurring outside this region. The goal is to extract a hologram evolution sequence from the video to feed a frame classifier (MobileVit) trained to evaluate the authenticity of each frame's hologram.

Pouliquen et al. \cite{pouliquen2024weakly} also introduced a weakly supervised classification model based on a triplet loss architecture. More recently, they proposed another approach \cite{pouliquentemporal} using a new generative approach oriented toward an Out-of-Distribution detection task, but it had not yet been fully published at the time this article was written.

Ay et al. \cite{ay2022open} proposed a method using Generative Adversarial Networks (GANs); however, it is challenging to assess in the same context due to its narrow scope and lack of comparability with conventional benchmarks. Kada et al. \cite{kada2022hologram} also proposed a method using handcrafted features based on hue and saturation similar to the MIDV-Holo baseline. Chapel et al. \cite{chapel2023authentication}, another proposed approach, employs Local Binary Pattern (LBP) comparisons to detect holograms. Although the two solutions produce visually similar output, it is challenging to compare them directly because they were not assessed using the MIDV datasets but on a small "homemade" dataset of real documents.

Some other research, such as Soukup et al. \cite{soukup2017mobile}, is not appropriate for smartphone-based applications since it depends on specialised hardware for hologram capture. In a similar vein, some investigations employ hyperspectral images to identify fraud and holograms \cite{mukundan2022portable}. Because a simple smartphone cannot capture hyperspectral images, such methods are not applicable in our context.

\section{VitransHolo Model description}
\label{sec:Model}

\begin{figure*}[tbhp]
\includegraphics[width=\textwidth]{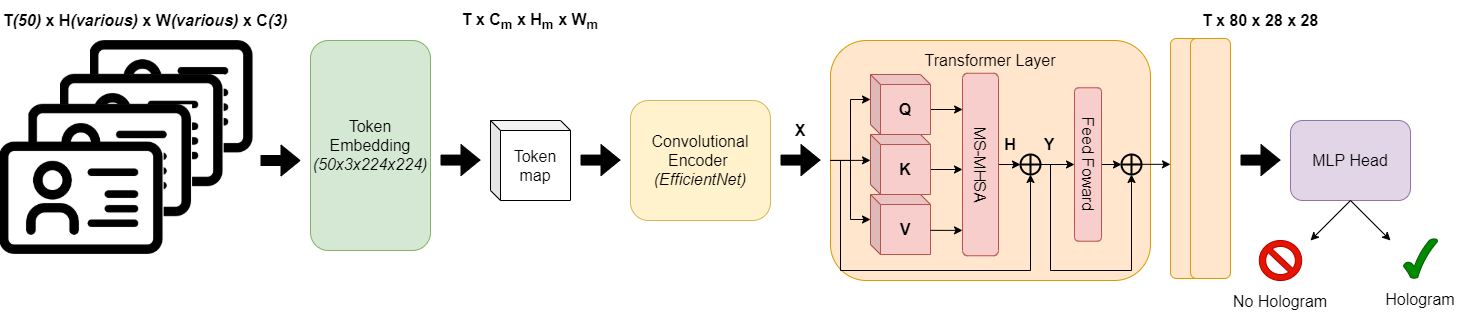}
\caption{ViTransHolo model architecture.} \label{img:vitransholo}
\end{figure*}

The model used for this experiment is ViTransHolo, our adaptation of a video transformer originally designed for face presentation attack detection : ViTransPAD \cite{ming2022vitranspad}. This simplified architecture has proven effective on the MIDV-Holo dataset \cite{SMC_paper}, so here we want to see if it is just as effective against dynamic attacks. Fig.~\ref{img:vitransholo} shows an illustration of the architecture, which is a lighter version that includes only 3 transformer layers instead of the original 6 (to reduce the number of parameters).

To briefly summarize the full process, the input videos are first cut and reduced to 50 equally spaced frames. A basic preprocessing step then follows (the \textbf{Token Embedding} block in Fig.~\ref{img:vitransholo}), in which a document tracking algorithm crops the ID from the background and resizes it to 224×224 pixels to match the model's input size requirements. This process involves no rotation or other transformation, just a crop from the original image that keeps as much of the document as possible before resizing. 
The frames are then encoded into a Time × Channel × Height × Width matrix. The feature extraction is carried out by the \textbf{Convolutional Encoder} block, implemented with EfficientNet \cite{tan2019efficientnet}. 
The extracted features are passed to a stack of three \textbf{Transformer Layers}, each enhanced with a Multi-Scale Multi-Head Self-Attention (MS-MHSA) mechanism. MS-MHSA is designed for fine-grained image discrimination, which is useful for thin hologram detection and for distinguishing them from imitations. Each attention layer is followed by a \textbf{Feed-Forward} block, which consists of two sequential modules, each comprising a convolutional layer followed by a ReLU activation. 
A Multi-Layer Perceptron (\textbf{MLP Head}) performs the frame-level classification. To summarize the model’s decision across the entire video sequence, the video-level prediction is computed by averaging the individual frame-level outputs.

For more details, please refer to the original publication \cite{SMC_paper}. The resulting architecture is a lightweight transformer, optimized for hologram detection. It requires fewer training samples, consumes fewer computational resources, and offers faster inference times, making it better suited for real-world deployment scenarios.

\section{Methodology}
\label{sec:Eval_Method}
\subsection{Dataset}
\label{subsec:Dataset}
\subsubsection{MIDV-Holo}
\label{subsubsec:MIDV-Holo}

MIDV-Holo \cite{midvholo} is a publicly available dataset composed of mock identity documents (ID cards and passports) from a fictional country. These mock documents are specifically designed to test holographic detection and recognition techniques, and they include holograms as a security feature.

The dataset includes ten different templates for each of the two primary document categories, passports and ID cards. Fifty ID cards and fifty passports are produced by creating five variations of each of the ten templates using fictional personal information. In addition, MIDV-Holo uses three distinct lighting conditions. The final result is 300 video clips, with 150 "original" videos for each document type.

\begin{figure}[thpb]
\centering
\includegraphics[width=\linewidth]{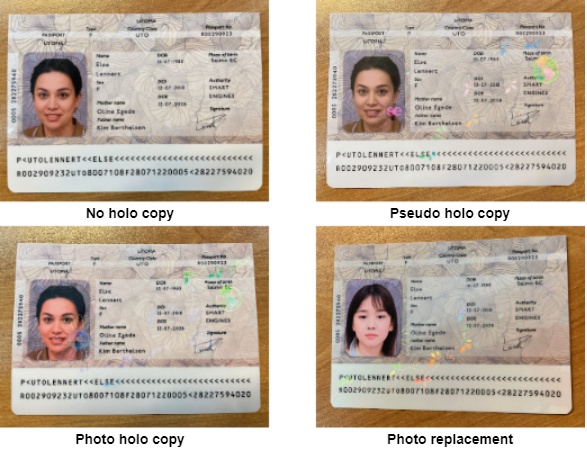}
\caption{Samples of each MIDV-Holo challenges.}
\label{img:MIDVHolo_samples}
\end{figure}

MIDV-Holo also includes "fraud" samples created from the same 100 mock documents to simulate fraud scenarios. These fall into four categories: (1) no hologram; (2) photocopied hologram; (3) pseudo-hologram with an artificial reflective surface; and (4) photo replacement, in which a printed patch is used in place of the original photo, overlaid with a part of the hologram. All of these categories are illustrated in Fig.~\ref{img:MIDVHolo_samples}. This produces 400 "fraud" video clips, in addition to the 300 "original" videos.

\begin{figure}[thpb]
\centering
\includegraphics[width=\linewidth]{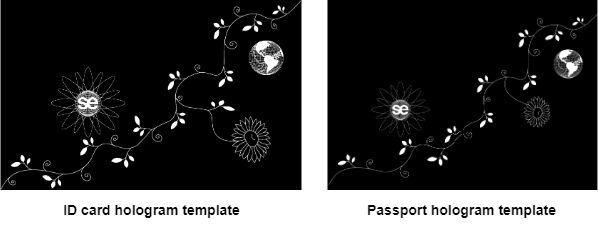}
\caption{MIDV-Holo hologram templates.} 
\label{img:MIDVHolo_templates}
\end{figure}

Although MIDV-Holo offers a number of useful and controlled tasks, its diversity is fairly limited. There are only two document classes in the dataset, and Fig.~\ref{img:MIDVHolo_templates} shows how similar the holographic templates used in each example are. Despite these four interesting challenges, the type of attack remains largely limited to static imitations, which allows researchers to focus simply on detecting variations within the video. 

\subsubsection{MIDV-DynAttack}
\label{subsubsec:MIDV-DynAttack}
To address this lack of diversity in attack types, especially dynamic attacks, a new dataset has recently been released: MIDV-DynAttack. This update adds twelve new types of fraud, most of which are dynamic ( i.e., they mimic the characteristics of holograms). MIDV-DynAttack uses the same mock documents as MIDV-Holo, with the same system of template variation, lighting variation, and fictional identity variation. The number of documents for each type of fraud ranges from 50 to 250, with one or two document types available (ID cards are always included, but passports are only included for some fraud types). 

\begin{figure}[thpb]
\centering
\includegraphics[width=\linewidth]{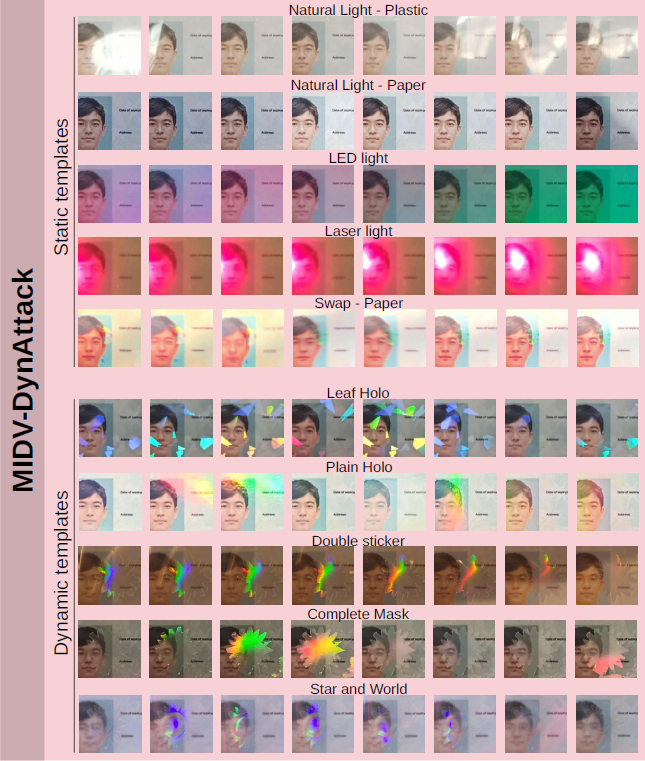}
\caption{MIDV-Holo hologram templates (illustration from \cite{Dynattack})} 
\label{img:MIDVDynattack}
\end{figure}

Below is an exhaustive list of fraud types, including a description, the number of documents, and the document type available (all of them are illustrated in Fig.~\ref{img:MIDVDynattack}) : 
\begin{itemize}
    \item (1) no holo/Natural Light Paper - [150 ID, 100 PSP] : basic fake document with the original template and no hologram
    \item (2) plastified noholo/Natural Light Plastic - [100 ID] : "no holo" document laminated to generate reflection
    \item (3) plastified lowreflect/Natural Light Plastic - [100 ID] : same as previously but with minimal reflection
    \item (4) plastified led/LED light - [50 ID] : "no holo" document laminated illuminated by LED light with color variation
    \item (5) laser/laser light - [50 ID] : "no holo" document laminated traversed randomly by a laser
    \item (6) swap - [50 ID, 100 PSP] : two "photo holo copies" of a document at two different stages that are rapidly interchanged
    \item (7) swap three - [50 ID] : same as previously with three documents/stages
    \item (8) leaf holo - [100 ID, 50 PSP] : template with hologram of distinctive polygonal shapes as leaves
    \item (9) plain holo - [100 ID, 50 PSP] : template with hologram all over the document displaying continuous diffraction patterns
    \item (10) double sticker - [50 ID] : naive imitation of the hologram template with two stickers of the two main parts (the "SE rosette" and the planet, see Fig.~\ref{img:MIDVHolo_templates})
    \item (11) holo complete mask [50 ID] : a rough mask of the hologram template pasted onto the document
    \item (12) holo star world/star and world [50 ID] : a better imitation than "double sticker" of the two main parts of the hologram template
\end{itemize}
 
In total, the dataset contains 1,200 documents and presents numerous interesting challenges for evaluating the model's ability to adapt to various fraud strategies. The main weaknesses of this dataset lie in the small number of samples and the absence of passport variants for several fraud types. The dataset doesn't contain any "origin" documents, which requires reusing those from MIDV-holo. This isn't really an issue, since the documents are based on the same data, but it does require artificially re-balancing the dataset by duplicating or data augmenting the “original” documents in order to avoid any bias caused by the over-representation of “fraud” documents.

\subsection{Training and Parameter Details}
\label{subsec:Parameters}
The model is trained using binary cross-entropy loss, with the Adam optimizer (learning rate = 5e-5; betas = [0.0, 0.99]) and a cosine annealing warm-up-restart scheduler to stabilize and accelerate convergence (first cycle steps=50, cycle magnification=1.0, max learning rate=learning rate $\times$ 10.0, min learning rate=learning rate / 10.0, warm-up steps=20, gamma=1.0). These parameters are the same than the original model. Training lasts 200 epochs with a batch size of 16 and an input of 50 images of size 224x224x3 per video. Validation is performed every five epochs, and the best-performing epoch's weights are kept at the end of the training. VitransHolo model has 3 transformer layers with 2 transformer heads. 

The implementation was developed using PyTorch. 

\subsection{Methodology \& measures}
\label{subsec:methodology}
All experiments follow a uniform evaluation protocol. The dataset is randomly split into five folds containing the same number of documents per class. Three folds are assigned to training, one to validation, and the last to testing (60\% training, 20\% validation, 20\% test). Each training run is repeated five times with different folds, following a conventional five-fold cross-validation procedure. The final reported performance corresponds to the average across these five runs, ensuring greater statistical robustness. Regarding the verification case, it should be noted that the Dynattack dataset suffers from a significant imbalance between positive and negative samples (300 positive to 1,200 negative). To partially rebalance the dataset, we duplicated the positive samples in both the training set and the validation set (increasing the training set from 180/750 to 360/750; pos/neg).

All images are pre-processed by extracting the document from the background and resizing it to 224x224. This pre-processing uses MIDV-Holo markup metadata for the images in this dataset, and equivalent metadata that we generated ourselves for MIDV-DynAttack. These markup data were generated using a SIFT descriptor and a homography technique with a template, then manually corrected in a few cases of failures, in order to exclude this aspect from our evaluation.

\section{Experimentation}
\label{sec:Exp}
For the purposes of our evaluation, we defined two use cases: detection and verification. The first consists of detecting whether or not a hologram is present in the image. This means that counterfeit types containing a “real” hologram (in the sense that it is indeed a hologram, even if not the authentic one sought in the “origin” case) are considered a positive class, and the model is trained accordingly for this specific scenario. In the verification case, the question is whether the hologram on the document is authentic. Only “origin” documents are considered valid; all others are considered forgeries. 

We therefore consider the detection case to be a simpler version of the verification case. This is based on the idea that separating detection from verification simplifies both tasks: on the one hand, it eliminates the need to question the authenticity of the detected hologram, and on the other, it eliminates the need to determine whether a hologram is present at all. The ultimate goal is to combine a detector and a verifier to achieve maximum performance. We will therefore evaluate ViTransHolo as a detector to assess its effectiveness in our design and as a verifier to compare it with state-of-the-art solutions.

\subsection{ViTransHolo vs DynAttack}
\label{subsec:Vitransholo_vs_DynAttack}
As a first experiment, we evaluated the model’s ability to detect holograms using standard training on 3 out of 5 folds (60\%) and then with progressively smaller  training samples. We reduced this to 1 fold for training, 1 for validation, and 3 for testing (to maximize statistical reliability by using all available samples), corresponding to 20\% of training. Next, we reduced the number of samples used for training and validation within these folds, according to each experiment (10\%, 5\%, 5-Shot, and 1-Shot). This allows us to assess the model's dependence on training samples (a scarce resource in our field). All of these initial experiments are summarized in Table~\ref{tab:Vitransholo_vs_DynAttack} (including the results by challenge, in order to analyze which types of fraud concentrate the most errors). We group classes into fraud-type categories: "static" includes all classes with a static template, "swap" and "swap three" form a single "Swap" category, and "dynamic" covers those with templates containing a fake hologram. Please refer to Figure~\ref{img:MIDVDynattack}, which shows the relationship between classes and fraud-types.\\

\begin{table*}[htbp]
\caption{ViTransHolo results with decreasing training samples. The "train" column \\ shows how many samples were used for training (as a proportion of the entire dataset).
}
\begin{center}
\resizebox{\linewidth}{!}{%
\begin{tabular}{|c|c|c|c|c|c|c|c|c|}
\hline
\multicolumn{5}{|c|}{\textbf{Detection}} & \multicolumn{4}{|c|}{\textbf{Classes Recall (\%)}}\\
\hline
\textbf{Train / Measures} & \textbf{FPR (\%)} & \textbf{Recall (\%)} & \textbf{Acc (\%)} & \textbf{F1-S (\%)} & \textbf{Origins} & \textbf{Static} & \textbf{Swap} & \textbf{Dynamic}\\
\hline
\textbf{60\%} & 0.25$\pm$0.34 & 98.80$\pm$0.56 & 99.29$\pm$0.42 & 99.26$\pm$0.44 & 99.67$\pm$0.75 & 99.82$\pm$0.41 & 99.6$\pm$0.87 & 98.22$\pm$2.21\\
\hline
\textbf{20\%} & 1.04$\pm$0.64 & 97.29$\pm$1.39 & 98.15$\pm$0.65 & 98.07$\pm$0.69 & 99.44$\pm$0.79 & 98.48$\pm$1.23 & 100$\pm$0 & 95.85$\pm$3.12\\
\hline
\textbf{10\%} & 2.75$\pm$2.72 & 94.31$\pm$1.42 & 95.83$\pm$1.58 & 95.64$\pm$1.59 & 97.33$\pm$1.38 & 96.3$\pm$4.33 & 99.33$\pm$0.83 & 92.3$\pm$4.3\\
\hline
\textbf{5\%} & 9.88$\pm$3.83 & 85.82$\pm$4.03 & 88.04$\pm$2.94 & 87.41$\pm$3.13 & 91.22$\pm$3.46 & 85.7$\pm$7.58 & 99.87$\pm$0.3 & 82.22$\pm$7.26\\
\hline
\textbf{5-Shot} & 28.42$\pm$7.58 & 86.49$\pm$3.92 & 78.8$\pm$2.94 & 79.83$\pm$2.2 & 85.22$\pm$7.25 & 60.67$\pm$12.65 & 95.6$\pm$8.08 & 87.33$\pm$4.71\\
\hline
\textbf{1-Shot} & 32.17$\pm$4.6 & 72.49$\pm$6.3 & 70.09$\pm$3.09 & 70.03$\pm$3.64 & 60.56$\pm$15.19 & 56.48$\pm$8.62 & 92.8$\pm$9.32 & 80.44$\pm$8.2\\
\hline
\multicolumn{5}{|c|}{\textbf{Verification}} & \multicolumn{4}{|c|}{\textbf{Classes Recall (\%)}}\\
\hline
\textbf{60\%} & 0.00$\pm$0 & 99.67$\pm$0.75 & 99.94$\pm$0.14 & 99.83$\pm$0.38 & 99.67$\pm$0.75 & 100$\pm$0 & 100$\pm$0 & 100$\pm$0\\
\hline
\textbf{20\%} & 0.05$\pm$0.07 & 98.22$\pm$2.27 & 99.61$\pm$0.47 & 98.98$\pm$1.24 & 98.22$\pm$2.27 & 99.94$\pm$0.14 & 100$\pm$0 & 99.93$\pm$0.17\\
\hline
\textbf{10\%} & 0.37$\pm$0.44 & 94.44$\pm$3.14 & 98.62$\pm$0.51 & 96.36$\pm$1.41 & 94.44$\pm$3.14 & 99.45$\pm$1.22 & 100$\pm$0 & 99.63$\pm$0.48\\
\hline
\textbf{5\%} & 2.45$\pm$1.47 & 89.44$\pm$3.83 & 95.98$\pm$1.46 & 89.63$\pm$3.68 & 89.44$\pm$3.83 & 97.52$\pm$2.09 & 99.87$\pm$0.29 & 96.30$\pm$3.75\\
\hline
\textbf{5-Shot} & 8.19$\pm$7.58 & 79.11$\pm$16.22 & 89.35$\pm$3.42 & 74.4$\pm$4.44 & 79.11$\pm$16.22 & 90.97$\pm$9.79 & 94.8$\pm$8.95 & 91.19$\pm$7.04\\
\hline
\textbf{1-Shot} & 0$\pm$0 & 0.11$\pm$0.25 & 80.67$\pm$0.05 & 0.22$\pm$0.49 & 0.11$\pm$0.25 & 100$\pm$0 & 100$\pm$0 & 100$\pm$0\\
\hline
\end{tabular}
}%
\label{tab:Vitransholo_vs_DynAttack}
\end{center}
\end{table*}

\subsubsection{Detection on DynAttack}
\label{subsubsec:Exp_detect}

The results are excellent from the 60\% down to the 10\% training samples sizes; the only errors are sparse and related to the quality of capture of documents that are very blurry and difficult to read. The results are better for detecting fraud classes without holograms than for those with holograms, while keeping an excellent recall on "origins". This could indicate a rejection bias in favor of the “no hologram” class when hologram detection fails, which suits our context perfectly. With only 5\% (73 total samples across 13 classes) and below, the model seems to be reaching its limits, although it initially achieves respectable results; the one-shot task is too difficult for it. It remains above the level of random chance everywhere, but 70\% accuracy is insufficient.

Overall, the results are very good, and the model is almost perfectly capable of learning to detect holograms; however, this requires having at least 10 to 20 samples per class, which remains difficult in practice. We now move on to the verification case.\\

\subsubsection{Hologram Verification}
\label{subsubsec:Exp_verif}

As a reminder, this scenario no longer aims to detect the presence of a hologram, but rather to verify its authenticity (i.e., only ‘origins’ is treated as positive). The results for sample sizes ranging from 60\% down to 5\%, presented in the second part of Table~\ref{tab:Vitransholo_vs_DynAttack}, are on par with, and even better than, those for detection. This is somewhat surprising, since verification is, in our view, a more complex task than detection; however, it is undoubtedly easier for the network to learn the patterns of the authentic hologram and reject everything else than to learn a more generic concept such as hologram detection. In more complex cases, this trend could reverse; we return to this point later. 
We observe only a few errors in the “origins” class (the only class containing positive cases). Here too, these errors occur on very blurry images where the hologram is poorly recognized. However, this does suggest a slight rejection bias, similar to what we observed in detection. This may be related to the significant under-representation of positive cases during training, although we sought to mitigate this effect by duplicating the positive cases in the training and validation sets (simply to re-balance their representation, without adding new samples). Few-shot training scenarios show a significant drop in performance, introducing a significant rejection bias toward the "origins" classes. The worst case is the one-shot scenario, where the model fails to train properly and rejects almost everything.

Overall, the results are excellent and exceed our expectations, particularly in the verification case, which we had expected to be more complex but ultimately proved simpler for the model. It requires relatively few per class (5 to 10, or 10+ for the "origins" class) to achieve fairly decent performance.

\subsection{Cross-dataset experimentation}
\label{subsec:Exp_crossdata}
In order to compare our results with the baseline proposed by Pouliquen et al.~\cite{Dynattack}, we conducted cross-dataset evaluations, following a protocol that mirrors theirs as closely as possible while adapting it to our architecture. The model was trained on the folds of MIDV-Holo, excluding “photo-replacement” samples, and then tested on the same small folds used by other methods (referred to as "sfolds"). We also ran a test on the entire MIDV-DynAttack dataset to obtain the most statistically reliable results possible (referred to as "FullDB"). To compensate for the lack of samples in the “origins” class (as a large proportion are used to train the model on midv-holo), we used data augmentation (i.e., applied random rotations, variations in contrast, brightness, and saturation to recover the class’s original representation). This experiment evaluates the model's ability to extend features learned on MIDV-Holo to unseen fraud cases, which is entirely plausible in our context.

The model is in no way designed or adapted to handle this type of situation, but we considered it interesting to analyze its behavior, given the excellent results obtained in the more traditional configurations, including the low training case. The most important result here remains hologram detection, which is the primary purpose of this tool, even though the expected results are significantly lower.\\

\begin{table*}[htbp]
\caption{Comparison on cross-dataset (MIDV-Holo to MIDV-DynAttack) evaluation}
\begin{center}
\resizebox{\linewidth}{!}{%
\begin{tabular}{|c|c|c|c|c|c|c|c|}
\hline
\multicolumn{5}{|c|}{\textbf{Verification}} & \multicolumn{3}{|c|}{\textbf{Classes Recall (\%)}}\\
\hline
\textbf{Methods / Measures} & \textbf{FPR (\%)} & \textbf{Recall (\%)} & \textbf{Acc (\%)} & \textbf{F1-S (\%)} & \textbf{Static} & \textbf{Swap} & \textbf{Dynamic}\\
\hline
\textbf{MIDV-Baseline \cite{midvholo}} & --- & 37.29$\pm$3.82 & --- & --- & 72$\pm$3 & 19$\pm$8 & 3$\pm$3\\
\hline
\textbf{Triplet-loss (WSL) \cite{pouliquen2024weakly}} & --- & 40.21$\pm$5.75 & --- & --- & 81$\pm$8 & 14$\pm$8 & 2$\pm$2\\
\hline
\textbf{HoloVerif \cite{Dynattack}} & --- & 70.17$\pm$9.17 & --- & --- & 93$\pm$5 & 28$\pm$12 & \textbf{61$\pm$13}\\
\hline
\textbf{ViTransHolo-sfolds (ours)} & 19.68$\pm$4.6 & \textbf{100$\pm$0} & 84.13$\pm$3.71 & 71.18$\pm$4.77 & \textbf{95.82$\pm$4.78} & \textbf{92.4$\pm$8.1} & 54.67$\pm$14.75\\
\hline
\multicolumn{8}{|c|}{\textbf{Results on the complete DynAttack dataset + data augmentation for class balancing of the ‘origins’ class}}\\
\hline
\multicolumn{5}{|c|}{\textbf{Verification}} & \multicolumn{3}{|c|}{\textbf{Classes Recall (\%)}}\\
\hline
\textbf{ViTransHolo-FullDB (ours)} & 19.52$\pm$4.12 & 98.41$\pm$0.17 & 83.61$\pm$3.41 & 67.91$\pm$4.41 & 95.24$\pm$3.44 & 91.68$\pm$7.08 & 56.22$\pm$11.9\\
\hline
\multicolumn{5}{|c|}{\textbf{Detection}} & \multicolumn{3}{|c|}{\textbf{Classes Recall (\%)}}\\
\hline
\textbf{ViTransHolo-FullDB (ours)} & 5.88$\pm$2.49 & 63.98$\pm$4.6 & 79.91$\pm$1.16 & 74.95$\pm$2.33 & 95.24$\pm$3.44 & 91.68$\pm$7.08 & 43.78$\pm$11.9\\
\hline
\end{tabular}
}%
\label{tab:Crossdata}
\end{center}
\end{table*}

\subsubsection{Hologram Detection}
\label{subsubsec:Exp_crossdata_detect}
This detection sub-section is provided mainly for illustrative purposes, as it is difficult to compare it to the state of the art, which focuses primarily on the verification task. The results are nevertheless shown in the last row of Table~\ref{tab:Crossdata}. They are indeed much lower than in the previous experiments.
This is especially true because the errors are concentrated in miss-classifications among fraud classes containing holograms: "double sticker" (85.2\%), "holo complet" (62.80\%), "holo star world" (50.80\%), "leaf holo" (60.27\%) and mainly "plain holo", which is almost entirely rejected, with only 4.80\% (all values are the Recall per class). The "origins" class, which is the most important class to detect, kept a 98.41\% Recall. These results reinforce our belief in a two-step approach, using this model as a detector and a differently designed model for verification that is better suited to handling unknown situations.\\

\subsubsection{Hologram Verification}
\label{subsubsec:Exp_crossdata_verif}
On the verification task, the model performs surprisingly well despite the very unfavorable conditions of transfer learning. Its recall is very high, as already observed for the detection task. However, there is much confusion regarding the fraud classes—particularly the dynamic ones (involving fake holograms)—which is understandable given that the model was originally designed as a hologram detection model. The model outperforms the state of the art in terms of overall recall (see the fourth row of Table~\ref{tab:Crossdata}) with 100\% recall for the “origins” class; however, precision is much lower due to confusion with dynamic fraud classes, which reduces the F1-score to 71.18\%. It is difficult to make a more direct comparison with the state of the art on this point, as prior work primarily uses recall in its evaluations.


Regarding each type of fraud considered independently, results show that the model is highly effective at detecting fraud without holograms, significantly outperforming the state of the art, particularly for the “swap” case, where it outperforms the state of the art by +64.4\% (+2.82\% on static attacks). However, it performs less well against dynamic attacks with a reduction of -6.33\%, which is a design-related weakness. The results on the full dataset confirm the trends already mentioned, although the results are slightly weaker.

All in all, the model performs much better than we expected in this context; on the detection task, the model is quite effective at identifying positive cases, but struggles a bit more to detect holograms it hasn’t been trained on. As for the verification task, the model appears to be a better verifier than state-of-the-art models as long as there aren’t too many dynamic template attacks—an issue that will need to be addressed before it can be used for this purpose.

\section{Conclusion}
The ViTransHolo model demonstrates consistent performance across a wide range of challenging scenarios, including limited training data and untrained classes. It outperforms the state of the art in many aspects, despite a different design philosophy, one more focused on hologram detection, which is ill-suited for detecting dynamic fraud with holograms. The results show that the model has learned to detect holograms effectively, although it is less robust when encountering holograms it has not seen before. It appears possible to improve upon these results by pairing the model with a verification system capable of compensating for these shortcomings, which will be our next objective.

\begin{credits}
\subsubsection{\ackname} 
This work was carried out as part of the Veridyc project (n°: ANR-21-CE39-0003), funded by the French National Research Agency (ANR). It benefited from access to the computing resources of the L3i laboratory, operated and hosted by the University of La Rochelle. It is financed by the French government and the Region Nouvelle-Aquitaine.
\end{credits}
%
%
%
\bibliographystyle{splncs04}
\bibliography{biblio}
\end{document}